\documentclass{article}
\usepackage{arxiv}
\usepackage{graphicx,booktabs,amsmath,amsfonts,microtype}
\usepackage[numbers,sort&compress]{natbib}
\usepackage[hidelinks]{hyperref}
\renewcommand{\shorttitle}{SpikeJev}
\title{SpikeJev: A Unified Probabilistic Decision Framework for Neuropixels Recordings}
\author{Qihang Jin\\
University of Science and Technology of China\\
\texttt{qihangjin@mail.ustc.edu.cn}}
\date{}
\newcommand{\figwidth}{.95}
\newcommand{\panel}[3]{\begin{figure}[htbp]\centering
\includegraphics[width=\figwidth\linewidth]{Fig/Fig#1.pdf}
\caption{\small\textbf{#2} #3}\label{fig:#1}\end{figure}}

\begin{document}
\raggedbottom
\setlength{\textfloatsep}{10pt}
\setlength{\intextsep}{9pt}
\maketitle
\begin{abstract}
A neural decoder can answer correctly even when it has misunderstood a question. SpikeJev makes these errors measurable by representing each trial as a probability distribution over 20 behavioral states and each question as a complete answer table over those states. We developed the framework on 60 mouse Neuropixels sessions and evaluated it on a self-selected, animal-disjoint cohort of 29 sessions from 22 mice, with chronological within-session fitting and test periods. This was a post hoc corrected evaluation of previously exposed test results. Across animals, the structured decoder improved full 20-state NLL over independent heads by 0.120 nats after correcting zero-contrast indexing, and over empirical state frequencies by 0.090 nats. The parser recovered all nine novel event partitions with familiar wording. After rephrasing, complete-table accuracy was 42.6\% on novel partitions and 64.8\% on seen partitions. On novel rephrases, averaging candidate programs reduced query NLL from 1.465 to 0.586 with the original implementation. Renormalizing the retained top-16 program mass reduced NLL to 0.471 and decision cost to 0.189, compared with 0.200 for the selected parse. These results separate state prediction, semantic interpretation, and selective decision quality.
\end{abstract}

\section{Introduction}
A mouse chooses the right side. Was the stimulus on the right? Did the mouse choose the wrong side on a high-contrast trial? Both questions concern the same neural recording, yet they ask about fundamentally different aspects of the trial. The first asks about a single stimulus attribute. The second asks how stimulus and choice relate conditional on contrast magnitude. Because trained animals usually choose correctly, stimulus and choice agree on most trials; a decoder that conflates the two variables can appear accurate overall while failing precisely on the rare trials where sensory evidence and behavioral action disagree.

Large-scale resources such as the International Brain Laboratory (IBL) brain-wide map support multi-session studies of neural activity during a shared visual decision task \citep{ibl}. Complementary standardized resources include the Allen Brain Observatory Neuropixels survey of visual responses \citep{allen_neuropixels}. Recent population models address cross-session heterogeneity by learning shared temporal representations of neural activity \citep{ndt,poyo,mtm,neds,beast}. These advances motivate a downstream question: how should a decoder represent dependencies among behavioral variables and support arbitrary questions about the same trial?

Recent EEG-Jev and EEGJev systems illustrate single-pass neural question answering on fixed physiological recordings \citep{jev,hou}. However, coupling a continuous neural encoder directly to unconstrained question tokens introduces two subtle failure modes. First, when a question targets an infrequent condition---such as an incorrect choice---an end-to-end predictor can achieve high trial accuracy merely by echoing the majority class (`false') without decoding the underlying disagreement. Second, agentic code-generation systems \citep{spikelab} and open-ended neural narration models \citep{neurrator} produce scripts or free-form descriptions whose trial-by-trial probabilistic semantics cannot be exhaustively audited.

SpikeJev resolves this ambiguity by strictly separating the neural evidence for a behavioral state from the symbolic interpretation of a question (Fig.~\ref{fig:1}). For each trial, a session-conditioned neural decoder estimates a single probability distribution over 20 feasible behavioral states formed by crossing choice with signed contrast condition. Independently, a frozen semantic compiler maps each natural-language question into an executable program represented by an answer type, an applicability domain, and a complete table of answers across those 20 states. Because the behavioral state space is finite and small, any compiled program can be verified exhaustively across every cell of the state table---including rare stimulus--choice conflicts that occur infrequently in the recordings.

\panel{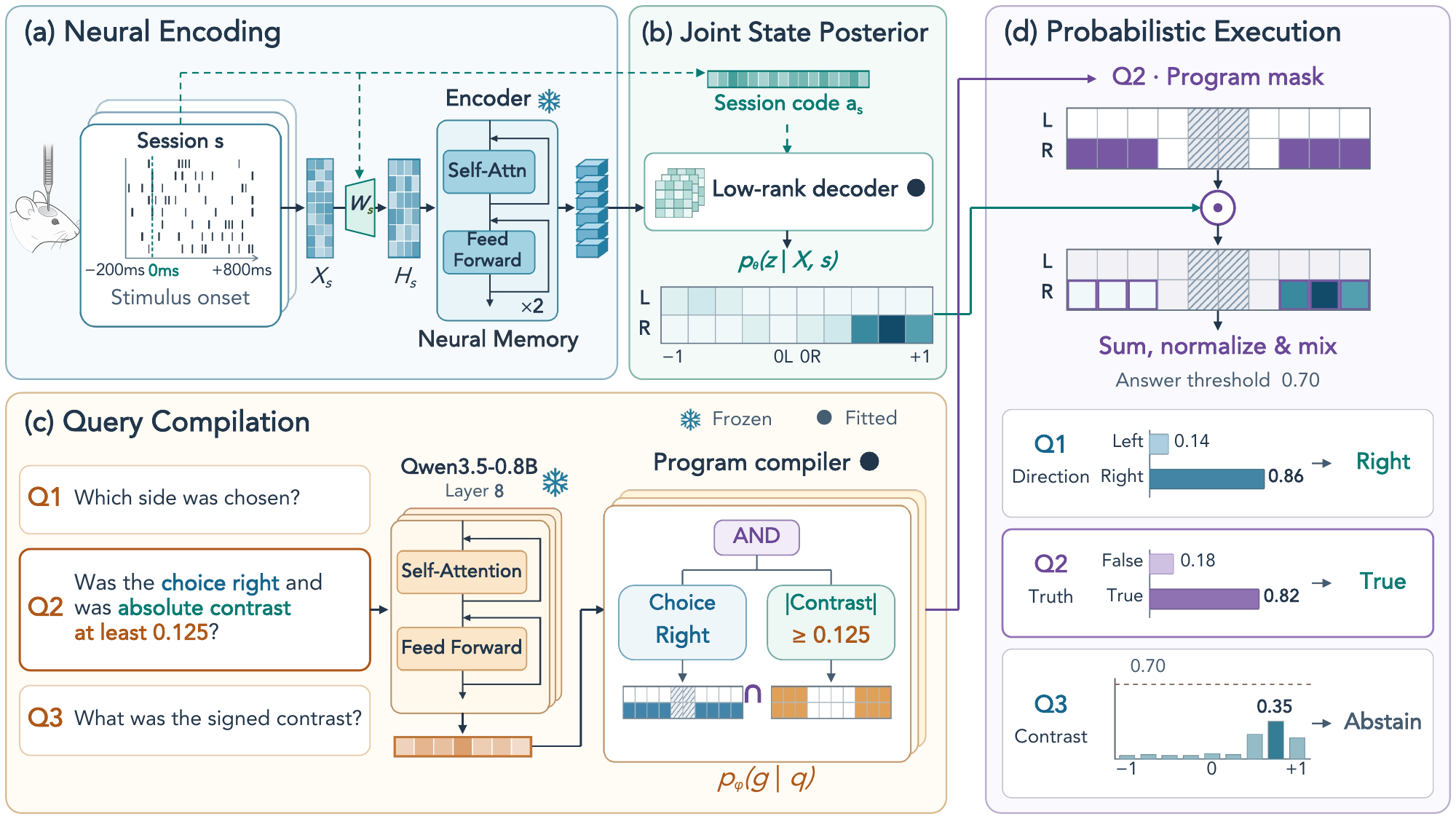}{One posterior per trial.}{A session-specific projection and shared temporal encoder feed a joint decoder. The lower branch compiles questions into programs. Each program sums the probabilities of states consistent with an answer. Hatched cells lie outside the question's applicability domain; they are undefined rather than false. In this example the same recording supports two confident answers and one refusal.}

To our knowledge, SpikeJev is the first Jev-style unified decision interface for Neuropixels recordings. This priority claim concerns the factored interface linking one neural posterior to exhaustive question answer tables, not neural-language systems generally or Neuropixels decoders generally. The complete answer table lets us distinguish semantic misinterpretation from neural state prediction errors. Together, our results show that structured posteriors improve state log loss, fresh wording can make parser errors offset neural gains, and the decision cost of program mixtures depends on whether retained program mass is renormalized. This factored architecture addresses three coupled questions:
\begin{enumerate}
\item \textbf{Joint neural decoding.} Does modeling a structured joint distribution over all 20 behavioral states improve state probability estimates over independent per-task heads, empirical state priors, and session-specific linear baselines---and do marginal decisions preserve conflict detection?
\item \textbf{Compositional language compilation.} When a frozen semantic compiler encounters novel combinations of predicates and fresh phrasings, can it recover the complete ground-truth answer table, and does averaging across candidate programs improve predictive log loss?
\item \textbf{Downstream decision risk.} When do gains in trial-level state probabilities and query log loss translate into lower combined error and refusal cost under selective prediction, rather than being offset by misinterpretation or excess abstention?
\end{enumerate}

We examine these questions in a two-cohort study of retrospective Neuropixels decoding (using a $-200$ to $+800$\,ms window around stimulus onset, with labeled trials available for session-level fitting). After developing the temporal encoder, low-rank session-conditioned readout, structured joint decoder, and parser on 60 sessions, we evaluate the frozen language system and freshly trained neural models on a post hoc corrected evaluation cohort of 29 sessions (22 mice) using 54 distinct Boolean question wordings on test results that had already been exposed. Our factorized analysis reveals clear dissociations across stages: the structured decoder lowers full 20-state NLL relative to independent heads ($-0.120$ nats after correcting zero-contrast indexing) and empirical state priors ($-0.090$ nats; this comparison is unaffected by the zero-contrast indexing issue) while predicting fewer marginal conflicts; the parser recovers all nine novel event partitions under familiar wording, with exact table recovery under rephrasing of 42.6\% on novel partitions and 64.8\% on seen partitions; and averaging over candidate programs lowers novel-fresh query log loss from 1.465 to 0.586 in the original implementation, while top-16 renormalization lowers it to 0.471 and decision cost to 0.189.

\section{Related work}

\paragraph{Multi-session neural decoding and population pretraining.}
Large-scale standardized recordings such as the IBL brain-wide map \citep{ibl}, the Allen Brain Observatory Neuropixels survey \citep{allen_neuropixels}, and studies of brain-wide behavioral priors \citep{prior} have enabled systematic comparisons of neural decoders across sessions, probes, and animals. Transformer architectures, introduced for sequence modeling through attention \citep{vaswani2017attention}, include Neural Data Transformers (NDT), which model temporal dynamics in binned spike trains \citep{ndt}. Selective state-space models such as Mamba offer another efficient sequence-modeling family, although we do not evaluate them here \citep{mamba}. To generalize across heterogeneous recording configurations without fixed neuron correspondence, POYO tokenizes individual spike events via latent perceptual tokens and cross-attention \citep{poyo}, while MtM studies masked modeling across diverse tasks using mouse neural data \citep{mtm}. POYO+ extends population decoding to multi-session, multi-task settings \citep{poyo_plus}, and POSSM explores hybrid state-space models for neural decoding \citep{possm}. More recently, NEDS introduces unified multi-modal neural encoding and decoding at scale \citep{neds}, and BEAST focuses on self-supervised representation pretraining from behavioral video \citep{beast}. Our work complements these representation-learning advances: rather than proposing a new pretraining objective, SpikeJev isolates what happens downstream of a shared temporal encoder when multiple attributes and compositional questions read out from a single joint behavioral posterior. For empirical grounding, our reference distributions pool trials across the fitting period, whereas work on subjective priors tracks how mice update expectations dynamically across consecutive trials \citep{prior}.

\paragraph{Jev interfaces and neural-language tools.}
EEG-Jev \citep{jev} pairs pretrained EEG encoders with language backbones under single-pass choice, scoring, and a \texttt{NOUL} output for proposition truth probability, using prior correction and temperature scaling across heterogeneous clinical sources. EEGJev \citep{hou} similarly evaluates multi-task EEG question answering via switching attributes and an explicit action-versus-refusal decision head (\texttt{Act}) on fixed recordings. Whereas EEG-Jev and EEGJev fuse neural and text features to predict task labels directly, SpikeJev restricts direct neural--text fusion to a comparator baseline (\texttt{Direct}) and interposes an inspectable 20-state table between the neural encoder and the question compiler.

Other emerging neural-language systems target fundamentally different interaction modes. SpikeLab \citep{spikelab} introduces an agentic text-to-analysis framework built on structured spike-train abstractions and bounded-autonomy skills to automate multi-step electrophysiology pipelines in code while guarding against silent methodological errors. NEURRATOR \citep{neurrator} learns multimodal alignments that translate single-cell neural population activity into open-ended semantic text narrations. By contrast, SpikeJev performs non-autoregressive, single-pass probabilistic evaluation of formal trial-level query tables, allowing answer errors to be decomposed cleanly into neural state misestimation versus semantic table miscompilation.

\paragraph{Compositional semantic parsing and probabilistic logic.}
Mapping natural-language questions onto formal operations over structured states draws directly on dependency-based compositional semantics \citep{liang} and neural probabilistic logic programming such as DeepProbLog \citep{logic}, which integrates differentiable perception with exact logical inference over discrete worlds. Benchmarks for compositional generalization---including CFQ \citep{cfq} and COGS \citep{cogs}---demonstrate that neural sequence models frequently fail when familiar primitives appear in unseen structural combinations or unfamiliar linguistic templates. Extending this separation to neural decoding, SpikeJev evaluates parser correctness by complete 20-state answer-table equivalence rather than surface form, and cross-varies predicate-family novelty (seen versus novel partitions) independently of phrasing novelty (familiar templates versus rewrites).

\paragraph{Calibration and selective prediction.}
Reliable downstream decisions require both calibrated probabilities and principled abstention. Temperature scaling adjusts logit sharpness on held-out calibration data to align confidence with empirical frequency \citep{guo}. Selective classification frameworks formalize the trade-off between error risk and coverage via an explicit reject option and risk--coverage curves \citep{risk,selective}. SpikeJev applies temperature scaling separately to structured joint decoders and independent factorized heads, and measures area under the risk--coverage curve (AURC) alongside fixed-cost selective loss. Our top-16 renormalization ablation separates candidate averaging from probability mass outside the retained candidates. Retaining and renormalizing candidate mass reduced selective decision cost while preserving the averaged candidate predictions.

\section{Methods}
\subsection{Behavioral state space and problem formulation}
In the IBL visual decision-making task, a mouse reports the side of a visual stimulus presented at varying contrasts \citep{ibl}. Rather than predicting behavioral attributes independently, SpikeJev represents every trial as a distribution over a finite table of 20 feasible behavioral states $z$ (Fig.~\ref{fig:1}). The two rows correspond to left and right behavioral choices. The ten columns represent eight nonzero signed contrasts and two zero-contrast conditions ($0_{\rm L},0_{\rm R}$) that preserve the side assigned for reward scoring.

Each cell specifies behavioral choice, feedback (correct versus incorrect), signed contrast, and---at nonzero contrast---stimulus side. Positive feedback indicates that the animal's choice matched the assigned side. At zero contrast, the two assignments share the same numeric contrast magnitude ($0$) but imply opposite feedback for a given choice, because the animal's choice remains observable while the visual stimulus has no visible side. A \emph{conflict} occurs on a nonzero-contrast trial when choice disagrees with stimulus side. By task and protocol definition, direction--threshold and conflict--threshold conjunctions exclude both zero-contrast assignments (spanning 16 states), including when the direction refers to choice, whereas feedback--threshold conjunctions retain all 20 states.

\subsection{Temporal spike encoder}
For each trial, we counted spikes across recorded units in ten 100-ms bins spanning $-200$\,ms to $+800$\,ms relative to stimulus onset. Within each session, we log-transformed spike counts and standardized each unit and time bin using statistics from the session's fitting trials. Because distinct neuronal populations are recorded in each session, a learned session-specific linear projection maps the unit population into a common 128-dimensional representation (D128), taking a session identifier to select the corresponding input projection. Two shared Transformer layers with four attention heads each process the ten-step sequence \citep{vaswani2017attention} and project each bin to 256 features. After supervised training on the behavioral labels, we froze the temporal encoder, flattened the ten-bin output sequence, and standardized the resulting 2,560 features within each session using fitting trials.

\subsection{Low-rank session-conditioned readout and structured decoding}
To adapt linear decision boundaries across recordings without fitting an unconstrained parameter matrix per session (Fig.~\ref{fig:2}a), we decompose the session- and task-specific weight matrix $W_{s,j}$ for session $s$ and task $j$ into a shared baseline plus a low-rank session modulation:
\[
 W_{s,j}=W_j^{(0)}+\sum_{k=1}^{16}a_{s,k}B_{j,k}.
\]
In the shared-code architecture (G16; Fig.~\ref{fig:2}b), stimulus and choice readouts share the 16-dimensional session coordinate vector $a_{s,k}$ while retaining task-specific weight bases $B_{j,k}$. We initialized these factors by decomposing separately fitted readouts and estimated intercept shrinkage on two chronological splits within the fitting period.

Even with identical marginal distributions for stimulus and choice, those two variables can agree on every trial or disagree on none (Fig.~\ref{fig:2}c). To capture joint dependencies across attributes in a single posterior, we construct a structured linear parameterization over the 20-state table. Let $x$ denote the 2,560-dimensional standardized feature row and $A$ the matrix of session codes across sessions, and let $U=\mathrm{orth}([\mathbf{1},A])$ be an orthonormal basis spanning the intercept and session codes. Each row of the design matrices $D$, $R$, and $V$ corresponds to one of the 20 behavioral states. The 11 columns of $D$ comprise centered choice and feedback indicators together with nine one-hot indicators for signed contrast; a complete QR decomposition of $D$ produces the nine columns of $R$ spanning its orthogonal complement (attribute interactions). The two columns of $V$ encode centered choice and half the sign of contrast (zero at either zero-contrast assignment). With $H_k$ a learned $2560\times 20$ matrix per session basis vector and $\tilde o_s$ a two-component offset centered across sessions, the structured logits and joint posterior are
\[
 W_s=\sum_{k=1}^{17} U_{sk}H_k,\qquad
 \ell_s(x)=xW_s[D,\tfrac12 R]^\top+bD^\top+4\tilde o_s V^\top,\qquad
 p_\theta(z\mid x,s)=\mathrm{softmax}(\ell_s(x))_z.
\]
Here $b$ is a shared row of 11 biases, and halving the interaction block $R$ multiplies the effective $L_2$ penalty on its coefficients by four. An additive ablation removes the $R$ block.

\renewcommand{\figwidth}{.80}
\panel{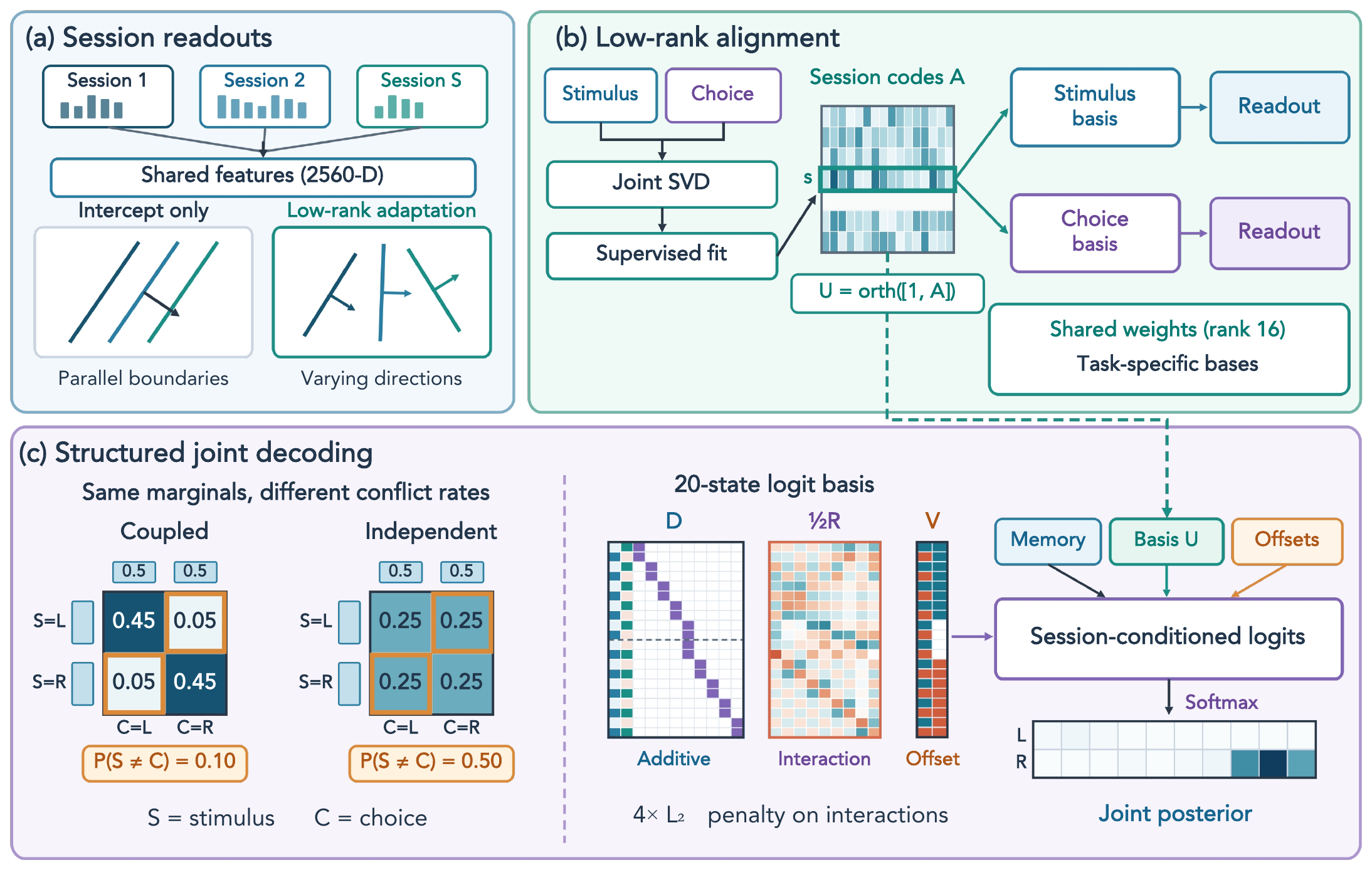}{Sharing information across recordings and tasks.}{(a) Session intercepts shift boundaries. Low-rank updates also rotate them. (b) A common session code weights task-specific bases. (c) Equal marginals can yield different conflict probabilities.}
\renewcommand{\figwidth}{.95}

To align both the full state distribution and individual task marginals, let $f_j$ extract stimulus side, choice, feedback, or signed contrast from a state $u$, let $S_j$ be the domain on which task $j$ is defined, and let $J(z)$ index the tasks defined for observed state $z$. We compute each task marginal by normalizing state probabilities over $S_j$ and minimize a combined joint-plus-marginal cross-entropy loss:
\[
 p_j(y)=\frac{\sum_{u\in S_j:f_j(u)=y}p_\theta(u\mid x,s)}
                  {\sum_{u\in S_j}p_\theta(u\mid x,s)},\qquad
 L(z)=-\tfrac12\left[\log p_\theta(z\mid x,s)+
 \sum_{j\in J(z)}\log p_j(f_j(z))\right].
\]
Using full-batch L-BFGS in double precision, we minimized the sum of trial losses regularized by $500\sum_k\|H_k\|_F^2+8\lambda\sum_s\|\tilde o_s\|_2^2$.

\subsection{Semantic compilation and probabilistic execution}
To translate a natural-language question $q$ into a formal table query without updating the language backbone, we extracted frozen token embeddings from layer 8 of Qwen3.5-0.8B \citep{qwen3_5}, applied layer normalization, and projected each token to 64 dimensions. The selected parser (\texttt{ClauseCompiler}) took the maximum of each feature over unpadded tokens and applied a $64\to 32\to 2$ MLP with GELU hidden activation \citep{gelu} to predict whether the question contained one or two clauses. A predicate head determined the target answer type.

When two clauses were detected, a linear head scored every internal token as a candidate separator, subtracting a quadratic midpoint prior $0.35d^2$ where $d$ is the token distance from the sequence midpoint. At evaluation time, we scaled this distance by $\min(1,20/n)$ for a question of length $n$. The highest-scoring token split the input into two nonempty spans; during training, ground-truth clause counts were supplied and gradients flowed through the discrete separator via a straight-through estimator. Within each span, six attention distributions computed via learned linear token scores pooled features for predicate family, variable, side, relation, comparator, and polarity. Each pooled vector was normalized and passed to a span-shared classifier with 6, 2, 2, 2, 4, and 2 outputs, respectively, while numeric thresholds were read directly from text. Together, these outputs populated 13 answer coordinates: two directions, two truth values, and nine signed contrasts.

Given any compiled program $g$ with applicability domain $S_g$, its posterior probability for answer $a$ is obtained by marginalizing the neural posterior $p_\theta(z\mid x,s)$ over consistent states:
\[
 p_g(a)=\frac{\sum_{z\in S_g} m_{g,a}(z)\,p_\theta(z\mid x,s)}
 {\sum_{z\in S_g}p_\theta(z\mid x,s)}.
\]
We evaluated three execution modes downstream of the neural posterior:
\begin{itemize}
\item \textbf{Symbolic:} $m_{g,a}(z)\in\{0,1\}$ uses the ground-truth target program's answer table as an oracle semantic reference.
\item \textbf{Peak:} selects the clause count, separator token, answer type, and applicability domain by hard argmax decisions while retaining soft slot probabilities within each clause (multiplying clause truth scores for conjunctions). Note that table agreement is scored from the highest-scoring answer in each row, so even a Peak parse with an exact answer table can differ slightly in log loss from Symbolic.
\item \textbf{Mixture:} enumerates candidate discrete programs by multiplying clause-count and slot probabilities (averaging over separator softmax weights for conjunctions), discards programs whose threshold count disagrees with the presence of a numeric threshold in text, and aggregates answer mass over the top $K=16$ highest-weight legal programs: $b_a=\sum_{g\in K} w_g p_g(a)$ with $w_g=p_\phi(g\mid q)$. Mass from discarded programs is left unassigned, and candidate scores are unnormalized over $K$. Under selective prediction with refusal cost $c=0.3$, the system answers only when $\max_a b_a \ge 1-c = 0.70$, and declines otherwise. In the renormalized variant, we set $b_a \leftarrow b_a / \sum_{g\in K}w_g$ and apply the same threshold to the resulting normalized answer probabilities.
\end{itemize}

\section{Experiments}
\subsection{Recordings, cohorts, and data splits}
We analyzed Neuropixels recordings from the IBL brain-wide map across three disjoint animal cohorts \citep{ibl}:
\begin{itemize}
\item \textbf{Development cohort:} 60 sessions from 60 mice comprising 9,518 recorded units, split chronologically into 8,779 fitting trials (one trial with a missing choice excluded from joint supervision) and 1,861 subsequent model-selection trials. Among the 1,662 selection trials with nonzero contrast, stimulus side and choice differed on 233 conflicts. Neural training on this cohort was repeated across seeds 42, 1337, and 3407.
\item \textbf{Corrected evaluation cohort:} after excluding all animals used in development or few-shot adaptation (Fig.~\ref{fig:S3}), the benchmark's official 29-session test split, and ten sessions reserved for future evaluation, we selected sessions with at least 250 eligible trials and 32 good units across probes passing overall quality and neural alignment checks. This yielded a self-selected, QC-compliant cohort of 29 sessions from 22 mice (3,564 units), disjoint from the benchmark's official 29-session test split. The D128 temporal encoder was jointly trained across these 29 sessions for each seed; the session-specific projections and downstream readouts condition on session identity. Within each session, trials were ordered by stimulus onset and partitioned chronologically into 70\% fitting, 15\% calibration, and 15\% testing, dropping overlapping input windows at split boundaries. Filtering left 7,454 training trials, 1,581 calibration trials, and 1,611 test windows, of which 1,603 had a valid joint state and 1,456 had defined stimulus and choice labels at nonzero contrast (LL: 682, LR: 114, RL: 74, RR: 586).
\item \textbf{Few-shot adaptation cohort:} ten additional mice held out exclusively for exploratory adaptation experiments using only 32 or 64 labeled trials per animal (Appendix; Fig.~\ref{fig:S3}).
\end{itemize}

\subsection{Model training, calibration, and comparators}
On the corrected evaluation cohort, we froze the language parser developed on the 60-session cohort and trained neural encoders and readouts anew on early trials of each session. We jointly trained D128 across all 29 evaluation sessions from scratch for 300 steps per seed, fitted G16 for 3,000 steps, and optimized Structured with session-offset regularization $\lambda=30$ for at most 500 L-BFGS iterations. For development encoder ablations (Fig.~\ref{fig:S2}), we also evaluated four external pretrained neural backbones under identical downstream fitting, noting that their pretraining corpora overlapped the development sessions.

We compared Structured against four neural and statistical baselines and one end-to-end neural--language baseline:
\begin{itemize}
\item \textbf{Session logistic:} four regularized logistic regression heads fitted independently to flattened per-session spike counts ($C=0.001$).
\item \textbf{Independent:} four separate task heads sharing D128 features and the G16 session code.
\item \textbf{Empirical state priors:} the global state prior estimated by pooling valid fitting states across all sessions, and a per-session empirical prior (both unsmoothed and Laplace-smoothed by adding 0.5 counts per state before normalization).
\item \textbf{Direct:} a two-probe neural--language reader consuming D128 features, the G16 session code, and frozen question embeddings, trained for 2,400 steps on ground-truth answers derived from training states across all 54 distinct evaluation wordings (9 seen-familiar, 18 seen-fresh, 9 novel-familiar, 18 novel-fresh). At inference, Direct predicted all 13 answer coordinates jointly without receiving target type or domain scope.
\end{itemize}

We calibrated probabilities on the 15\% held-out calibration split using temperature scaling weighted equally per animal \citep{guo}. Structured used the locked interaction model ($\texttt{interaction=True}$; Fig.~\ref{fig:4}b also reports the interaction ablation) and a single positive temperature on the joint 20-state distribution, whereas separate-head baselines fitted one temperature per task head and multiplied the four calibrated probabilities across each feasible state before normalizing over all 20 states. At zero contrast, where stimulus side is undefined, the original product-of-heads construction indexes $p_{\rm stim}(\mathrm{R})$ for both $0_{\rm L}$ and $0_{\rm R}$ (since the missing index $-1$ selects the last column). For the corrected calculation, we replaced this factor with $[p_{\rm stim}(\mathrm{L})+p_{\rm stim}(\mathrm{R})]/2=0.5$ on zero-contrast states and renormalized over all 20 states. This changed the Structured-minus-Independent animal-equal NLL difference from $-0.1272$ to $-0.1204$ nats, a reduction in magnitude of 0.0068 nats (about 5.3\%), and changed the number of animals favoring Structured from 21/22 to 22/22. Comparisons of individual task marginals use the heads directly. Both the parser and the decision threshold remained fixed across all evaluations.

\subsection{Question inventory and compositional protocol}
To isolate event semantics from linguistic phrasing (Fig.~\ref{fig:3}a,b), we trained \texttt{ClauseCompiler} on 786 training texts that included 54 extra phrasings of existing events. Each training batch sampled 12 examples from each of four categories (direction, numeric, single proposition, and conjunction) and ran 900 AdamW updates \citep{adamw} (learning rate 0.002, gradient norm cap 5) on the sum of clause-count and slot cross-entropy losses, selecting the parser checkpoint by exact answer-table recovery on 48 development rewrites. Even when a question named both alternatives, the parser had to infer the target answer type.

\panel{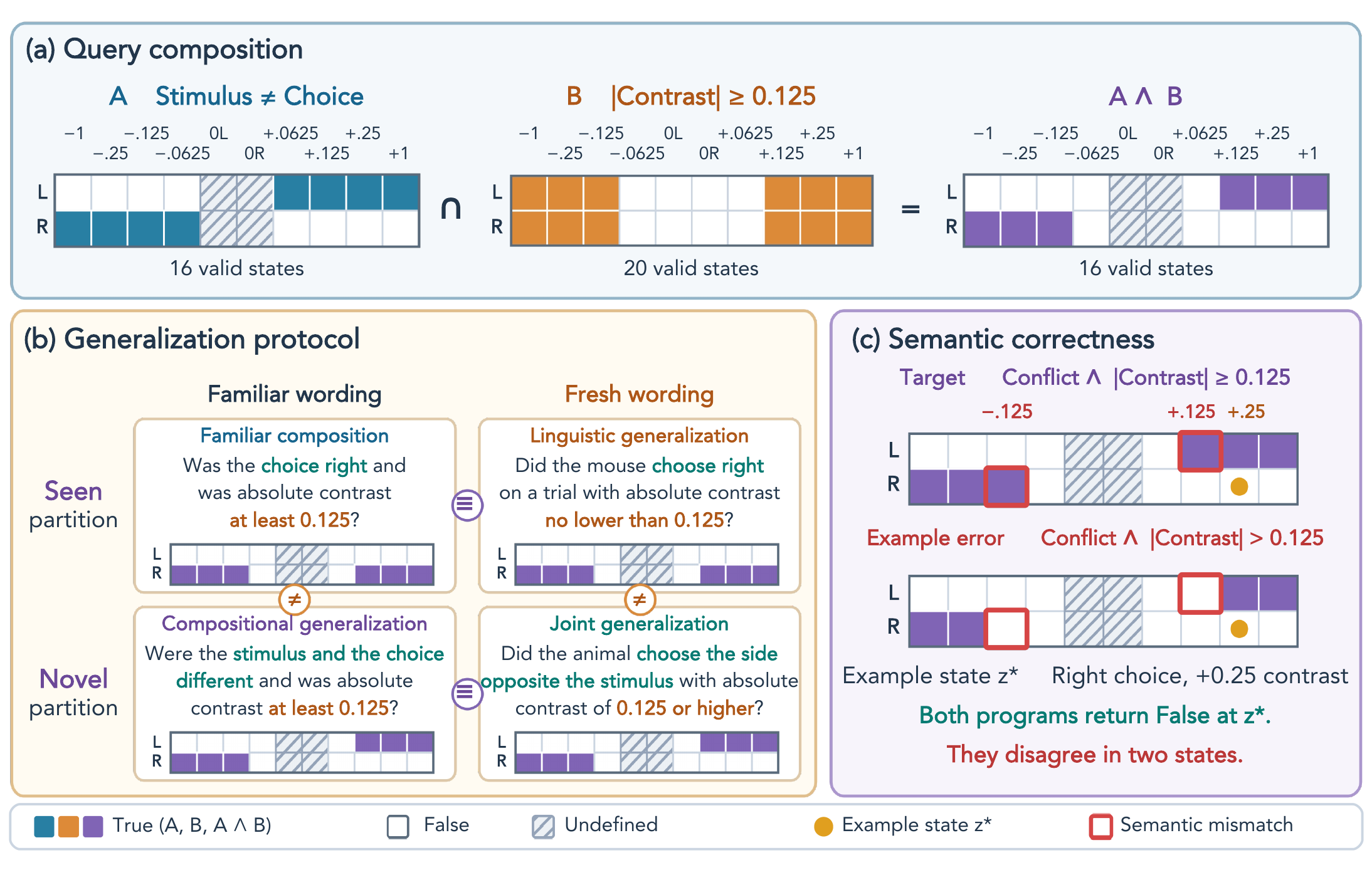}{Event novelty and wording novelty.}{(a) A conjunction takes the intersection of its clause domains. Hatched cells lie outside the applicability domain (undefined), as in Fig.~\ref{fig:1}; white cells represent false answers. (b) Each event has one familiar formulation and two rewrites. (c) Only two states distinguish the thresholds.}

Before testing on the evaluation cohort, we fixed 54 Boolean conjunction questions formed by crossing predicate novelty with phrasing novelty (Fig.~\ref{fig:3}b). Candidate partitions were screened against all training tables for equivalence, complementation, and agreement on smaller domains:
\begin{itemize}
\item \textbf{Nine seen partitions} combine a direction predicate with a contrast magnitude threshold (16 states in scope).
\item \textbf{Nine novel partitions} combine either stimulus--choice conflict (six partitions, 16 states in scope) or positive feedback (three partitions, all 20 states in scope) with a magnitude threshold.
\end{itemize}
The inventory contains 54 distinct question wordings: 9 seen-familiar, 18 seen-fresh, 9 novel-familiar, and 18 novel-fresh. Within each novelty family, the 9 familiar wordings produce 27 question--parser evaluations and the 18 fresh wordings produce 54. Across seen and novel families, this is 54 familiar and 108 fresh question--parser evaluations. Parser outputs do not depend on neural seed; crossing them with three neural seeds repeats trial-level scoring, not semantic evaluations. As illustrated in Fig.~\ref{fig:3}c, two programs that agree on common trials such as $z^*$ (a right choice at $+0.25$ contrast where choice matches stimulus) can nevertheless differ on specific threshold boundary cells such as $(-0.125,\mathrm{R})$ and $(+0.125,\mathrm{L})$. We scored a parse as exact only when its inferred answer type, applicability domain, and argmax answer at every state in scope matched the ground-truth table. Peak's predicted table was used post hoc solely to stratify Peak and Mixture outcomes, while trial-level scores were always evaluated on the true target domain. Under Symbolic execution, applying the global state prior reproduced the exact fit-query true fraction among eligible training trials. For language encoder controls (evaluated in Fig.~\ref{fig:5}d), we retrained the same parser architecture on frozen token features from MPNet (layer 4) \citep{mpnet}, Qwen2.5-1.5B (layer 9) \citep{qwen2_5}, Qwen3-0.6B (layer 9) \citep{qwen3}, and Qwen3.5-2B (layer 8) \citep{qwen3_5}, alongside a nearest-template TF--IDF retrieval baseline.

\subsection{Metrics and uncertainty}
We measured negative log likelihood (NLL) in nats with a probability floor of $10^{-12}$. Full 20-state NLL averaged over all valid test windows. For nonzero-contrast stimulus--choice comparisons (Table~\ref{tab:pair}), we averaged marginal NLL and balanced four-pair joint NLL within each of the four label pairs (LL, LR, RL, RR) and weighted the four pairs equally so common congruent pairs do not dominate; uniform predictions yield $\log 2$ and $\log 4$, respectively. Conflict both-correct rate (CBC) measured the fraction of conflict trials on which both marginal argmax predictions were correct, alongside marginal disagreement rate. For conditional AUROC, we centered log odds within each session, stratified by session, absolute contrast, and the opposing label, and weighted strata containing both classes by trial count. Within-session shuffles ran 100 permutations (allowing fixed points in the corrected evaluation and excluding them in the development alignment check).

Downstream question answering was averaged over eligible trials per wording, over wordings per partition, and over partitions within each group. Under selective prediction, correct answers cost $0$, errors cost $1$, and refusals cost $c=0.3$ (corresponding to answering whenever $\max_a b_a \ge 0.70$). Coverage is the fraction of accepted queries, accepted accuracy uses the same trial-wording-partition weighting, and AURC integrates selective error over coverage with linear interpolation across confidence ties.

Every fit--parse combination was scored independently before averaging: three neural fits were crossed with three parser fits ($3\times 3$) for Peak and Mixture, while Symbolic used the three neural fits and Direct used three end-to-end fits. For development ablations we resampled animals and recomputed pooled losses; for the corrected evaluation we averaged repeated fits within animal, weighted all 22 animals equally, and computed 95\% percentile bootstrap intervals from 10,000 paired animal resamples (seed 20261213) \citep{field_welsh}, unadjusted for multiple comparisons and conditional on the fixed question set.

\subsection{Evaluation corrections}\label{sec:audit}
We report the 29-session evaluation as a post hoc corrected evaluation on previously exposed test results, following two audits triggered by inspection of initial test scores. First, preprocessing had inverted IBL choice labels; we discarded the initial scores, restored $+1$ for left and $-1$ for right, and retrained affected models with identical splits, architectures, and hyperparameters (a separate check confirmed that all 10,639 answered development trials already used the correct mapping). Second, trial numbers repeated across sessions, so matching predictions on trial number alone mismatched 1,032 of the 1,611 test windows across sessions. We re-aligned the saved predictions to corrected labels using both session and trial identifiers and verified animal identities (recovering Direct session identities from its fixed export order without retraining).

\section{Results}
\subsection{Session-conditioned readouts and structured state estimation}
Holding the D128 temporal features fixed on the 60-session development cohort, we compared readout parameterizations across sessions (Fig.~\ref{fig:4}a). To prevent common stimulus--choice pairs from dominating the evaluation, we averaged the two marginal NLLs within each nonzero stimulus--choice pair and weighted the four pairs equally. A single shared linear readout scored 0.672 nats. Adding session intercepts reduced balanced marginal NLL to 0.654, and allowing weights to vary across sessions reduced it to 0.609 using separate rank-16 factors per task. Constraining stimulus and choice readouts to share a 16-dimensional session code (G16) preserved almost all of this gain at 0.612 nats.

On the 233 development conflict trials where stimulus and choice disagreed, G16 identified both labels simultaneously (CBC) 29.6\% of the time, compared with 16.8\% under within-session shuffling. With session intercepts alone, the corresponding rates were 20.7\% and 14.8\%.

\panel{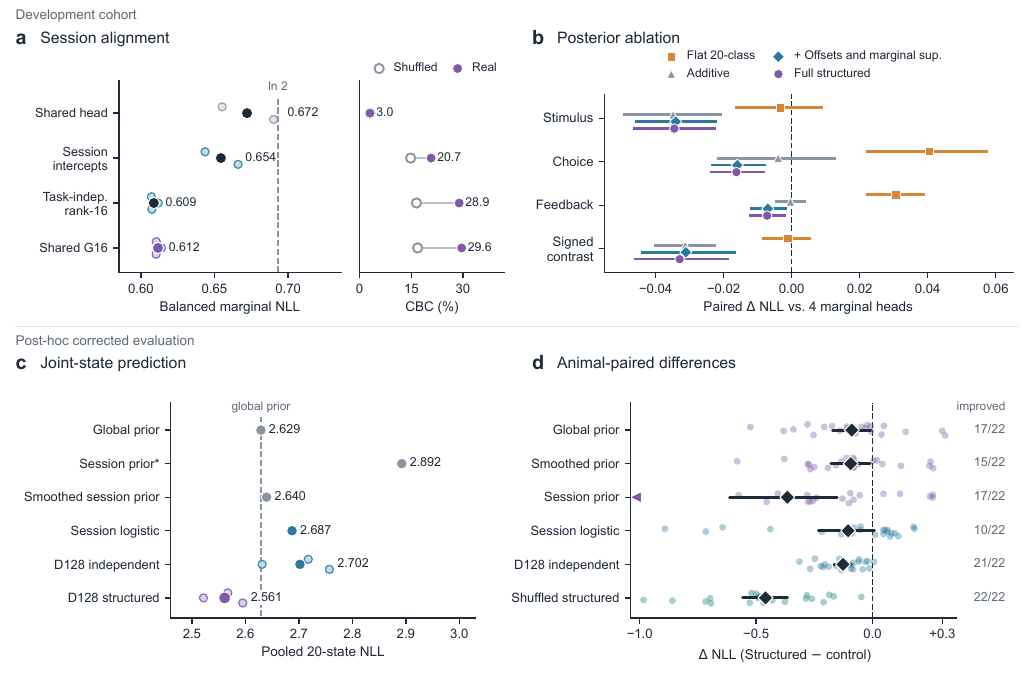}{Neural evidence across two cohorts.}{(a,b) Development comparisons use the same selection trials. CBC measures recovery of both labels on conflicts. Panel b contrasts marginal losses against four separate heads. (c) Pooled full 20-state NLL on 1,603 valid trials using the original zero-contrast indexing. (d) Plotted animal-paired differences, 95\% animal-bootstrap intervals, and counts use the original indexing; corrected comparisons are reported in the text. The unsmoothed session prior (*) assigns zero mass to some observed states, and the triangle marks one comparison below $-1.0$.}

Evaluating each behavioral task at its empirical frequency relative to four separate heads (Fig.~\ref{fig:4}b), an unstructured flat 20-class classifier increased choice and feedback NLL by 0.041 and 0.031 nats, respectively. By contrast, an additive structured model sharing coefficients across states with matching attributes lowered stimulus and signed-contrast losses by 0.035 and 0.031 nats, while choice and feedback differences remained small with 95\% intervals spanning zero. Adding session-specific offsets and joint-plus-marginal supervision reduced choice and feedback losses relative to the four separate heads by 0.016 and 0.007 nats, respectively, while adding attribute interactions ($R$) yielded little further change; this comparison reflects the combined contribution of session biases and marginal supervision.

\subsection{Full state log loss gains coexist with reduced conflict detection}
In the post hoc corrected evaluation across 29 sessions from 22 mice (1,603 valid test windows), the structured decoder (Structured) achieved a pooled full 20-state NLL of 2.561 nats, compared with 2.702 for independent heads sharing D128 and G16 (Independent) and 2.687 for session-specific logistic regression fitted directly to binned spike counts (Fig.~\ref{fig:4}c). These plotted pooled values retain the original zero-contrast indexing for the product-of-heads model; the corrected animal-equal comparison is reported below.

However, the animal-paired advantage depended strongly on the comparator (Fig.~\ref{fig:4}d). The figure retains the original product-of-heads indexing, for which the pooled Independent full 20-state NLL was 2.702 nats. With the undefined zero-contrast stimulus factor replaced by the mean of the left- and right-stimulus probabilities and the 20-state product renormalized, pooled Independent NLL was 2.696 nats. After this correction, Structured improved over Independent in all 22 animals, with a mean paired full 20-state NLL difference of $-0.1204$ nats (95\% animal-bootstrap interval $[-0.1547,-0.0878]$). The original indexing gave $-0.127$ nats and 21 of 22 animals. The correction reduced the estimated magnitude by about 5.3\%. Relative to session-specific logistic regression, the corrected mean difference was $-0.097$ nats (95\% interval $[-0.217,0.012]$), with Structured lower in 11 of 22 animals. Under the original indexing, the mean difference was $-0.105$ nats ($[-0.233,0.007]$), with Structured lower in 10 of 22 animals. On individual marginal tasks, point estimates favored session logistic regression for stimulus, choice, and feedback and Structured for signed contrast, with all four paired intervals crossing zero. The compared probability constructions also differed across models: Structured fitted a single temperature on the 20-state distribution, whereas separate-head baselines calibrated individual heads before multiplying and renormalizing them.

Structured also outperformed empirical frequency baselines: the global state prior scored 2.629 nats pooled, and Structured improved on it in 17 of 22 animals with a mean paired difference of $-0.090$ nats ($[-0.171,-0.007]$). Shuffling Structured's predictions within session increased its mean animal-averaged loss by 0.460 nats ($[0.366,0.558]$), confirming that the gain over a fixed frequency table reflects trial-specific neural alignment. By contrast, unsmoothed per-session frequencies jumped to 2.892 nats pooled because just 19 test trials fell into states unobserved in the corresponding session's training split, contributing 0.328 nats; $+0.5$ Laplace smoothing lowered this prior to 2.640 nats.

\begin{table}[htbp]\centering\small
\caption{Stimulus and choice on the corrected cohort. The two NLLs balance four label pairs. On the 188 conflict trials, Disagree is the frequency of different marginal predictions and CBC requires both labels to be correct. Conditional AUROCs match session, magnitude and the other label.}\label{tab:pair}
\begin{tabular}{lrrrrrr}\toprule
&\multicolumn{2}{c}{Balanced NLL}&\multicolumn{2}{c}{True conflicts}&\multicolumn{2}{c}{Conditional AUC}\\
\cmidrule(lr){2-3}\cmidrule(lr){4-5}\cmidrule(lr){6-7}
Readout & Marginal & \shortstack{Balanced four-pair\\joint NLL} & Disagree & CBC & Stimulus & Choice\\\midrule
Session logistic & .654 & 1.736 & 26.1\% & 21.3\% & .686 & .696\\
D128 independent & .660 & 1.743 & 29.8\% & 23.2\% & .647 & .668\\
D128 structured & .674 & 1.515 & 17.0\% & 13.3\% & .659 & .665\\
Uniform reference & .693 & 1.386 & --- & --- & .500 & .500\\\bottomrule
\end{tabular}\end{table}

Balancing equally across the four nonzero-contrast stimulus--choice pairs (Table~\ref{tab:pair}), Structured achieved the lowest balanced four-pair joint NLL (1.515) among learned models, though all learned models exceeded the uniform reference ($\log 4 = 1.386$). The two rare discordant pairs contain 188 of 1,456 trials (12.9\%) but receive half the total weight in this metric; the uniform reference therefore beats these models on this deliberately prevalence-balanced score, even though it is not competitive on the pooled full 20-state NLL. On the 188 conflict trials alone, Structured assigned higher average probability to disagreement than Independent (0.239 versus 0.224) and lower log loss to the observed pair (2.243 versus 2.613). Yet its two marginal argmax predictions disagreed on only 17.0\% of conflicts, compared with 29.8\% for Independent (and 26.1\% for Session logistic).

Because recovering both labels on a conflict requires the marginal predictions to disagree, and both models predicted the correct orientation on roughly 78\% of such disagreements (CBC divided by Disagree), Structured's lower CBC (13.3\% versus 23.2\% for Independent) stemmed almost entirely from predicting fewer marginal disagreements. Because Structured derives both marginals from one joint posterior dominated by congruent diagonal states, shifting probability mass toward disagreement can still leave both marginals pointing to the same side (Fig.~\ref{fig:S1}d), whereas separate heads make the two argmax choices independently.

\section{Compositional query evaluation}
\subsection{The parser recovered novel events more reliably with familiar wording}
With familiar template wording, all three parser fits recovered the complete 20-state answer table for every partition, including all nine novel conflict and feedback partitions (Fig.~\ref{fig:5}a). Fresh rephrasing sharply degraded exact recovery to 35/54 question--seed evaluations (64.8\%) on seen partitions and 23/54 (42.6\%) on novel partitions (18 distinct questions $\times$ 3 parser seeds in each fresh-wording group, reused across neural seeds and animals).

Error modes differed markedly across partition novelty. For rewrites of seen partitions, 35 of the 37 parses that identified the correct domain scope also recovered the complete answer table. For novel rewrites, 52 of 54 parses predicted the expected Boolean type and 47 matched the applicability scope, yet only 23 recovered all cell answers correctly---indicating that the bottleneck under rephrasing shifted from domain selection to slot assignment within the domain.

\panel{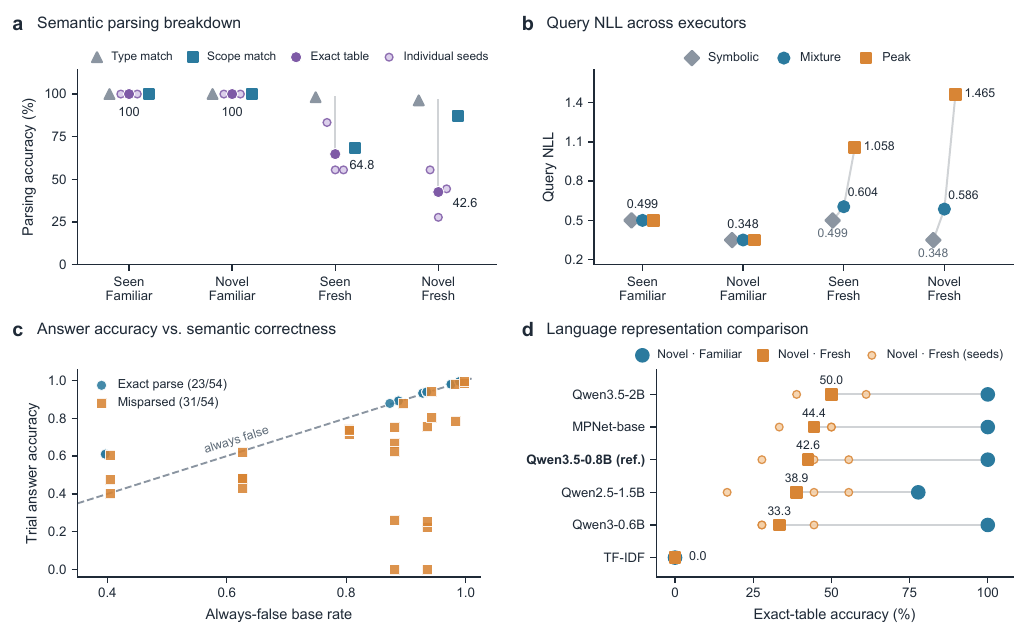}{Recognition of event semantics.}{(a) Type, scope and complete table agreement. (b) Corrected query loss with the target program (Symbolic), selected parse (Peak) or program mixture. (c) Trial accuracy against the frequency of false answers, for 54 novel rewrite--seed combinations (23 exact, 31 incorrect), averaging over neural fits. (d) Frozen-representation ablations on novel partitions under familiar and fresh wording, with nearest-template retrieval as a reference.}

Holding the Structured neural posterior fixed, we compared Symbolic, Peak, and Mixture execution (Fig.~\ref{fig:5}b). Under Symbolic execution, query NLL on novel partitions stayed at 0.348 nats across both wording conditions. Peak matched Symbolic to three decimal places under familiar wording (0.348) but spiked to 1.465 nats under fresh rephrasing. Averaging over up to 16 candidate programs (Mixture) cut query NLL on rephrased novel events back down to 0.586 nats. In the original implementation, probability assigned to discarded or illegal candidates remains unassigned rather than being redistributed over the retained programs. We also evaluated a no-retraining variant that renormalizes the retained top-16 program mass. On novel-fresh queries, it reduced NLL from 0.586 to 0.471 and decision cost from 0.213 to 0.189, with 51.5\% coverage and 91.7\% accepted accuracy. Compared with Peak (57.0\% coverage and 87.9\% accepted accuracy), this trades 5.5 percentage points of coverage for 3.8 points of accepted accuracy. The AURC is 0.096 on novel-fresh queries, compared with 0.120 for the original mixture, 0.117 for Peak, and 0.052 for Symbolic. On seen-fresh queries, AURC is 0.161 after renormalization, compared with 0.181 for the original mixture and 0.173 for Peak. In this replay, the decision-cost increase is attributable to leaving probability mass outside the retained top-16 candidates unassigned rather than to averaging over programs.

Across the 31 incorrect parses of novel rewrites, trial-level accuracy tracked the empirical false-answer prevalence: four incorrect parses still exceeded 90\% trial accuracy near the always-false curve while four dropped below 26\% (Fig.~\ref{fig:5}c). Unlike exact table agreement---which depends solely on parser and question---raw trial accuracy depends on how often the recordings visit states where two tables disagree. On the Novel--Fresh question set, the frozen Qwen3.5-2B representation averaged 50.0\% exact table recovery across three seeds, 7.4 percentage points above the Qwen3.5-0.8B reference mean of 42.6\%. Its best seed reached 61.1\%. Seed-to-seed variation was about $\pm20$ percentage points, comparable to the differences between encoders (Fig.~\ref{fig:5}d).

\subsection{When does neural evidence improve question answering?}
To measure how much trial-specific neural predictions contributed beyond base-rate statistics, we substituted the global state prior for the neural posterior while holding each executor fixed (giving the \emph{fit-query prior} under Symbolic). Under Symbolic execution, Structured lowered animal-averaged query NLL relative to the global prior by $-0.0415$ nats on seen partitions ($[-0.0616,-0.0214]$) and $-0.0083$ nats on novel partitions ($[-0.0214,0.0024]$, Fig.~\ref{fig:6}a). Thus neural evidence consistently helped on seen events, whereas the interval on novel events included zero (noting that seen and novel partitions differed in both predicate family and event prevalence).

\panel{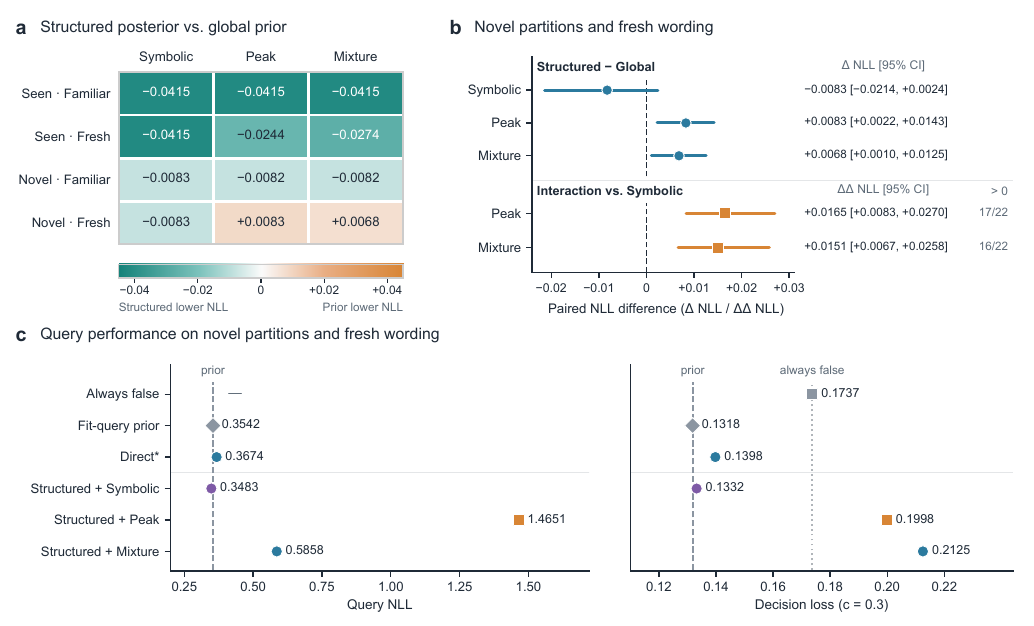}{Replacing neural estimates with empirical frequencies.}{(a,b) Each comparison uses the same executor on both sides. Negative animal-paired differences favor neural evidence. (c) Novel rewrites; Structured + Mixture shows the original non-renormalizing implementation. The fit-query prior uses the target event. Direct (*) received supervision on these wordings. Always false yields no probability score.}

Critically, on rephrased novel events under Peak execution, replacing the global prior with the neural posterior reversed sign and \emph{worsened} query NLL by $+0.0083$ nats ($[0.0022,0.0143]$; paired shift from Symbolic $+0.0165$ nats, $[0.0083,0.0270]$, positive in 17 of 22 animals, Fig.~\ref{fig:6}b). When a compiled table misinterprets a question, sharper neural state estimates map confidently observed neural states onto the wrong truth values.

\begin{table}[htbp]\centering\small\setlength{\tabcolsep}{4.5pt}
\caption{Later-trial performance. Each cell gives NLL / decision loss at refusal cost 0.3. Direct saw all 54 wordings during fitting. The renormalized mixture divides the retained top-16 answer mass by its total. Novelty refers to the frozen parser.}\label{tab:qa}
\begin{tabular}{lrrrrr}\toprule
Partition and wording & Fit-query prior & Direct & Peak & Original mixture & Renormalized mixture\\\midrule
Seen, familiar & .539 / .223 & .558 / .237 & .499 / .207 & .500 / .207 & .499 / .207\\
Seen, fresh & .539 / .223 & .544 / .226 & 1.058 / .241 & .604 / .246 & .543 / .230\\
Novel, familiar & .354 / .132 & .372 / .146 & .348 / .133 & .349 / .133 & .348 / .133\\
Novel, fresh & .354 / .132 & .367 / .140 & 1.465 / .200 & .586 / .213 & .471 / .189\\\bottomrule
\end{tabular}\end{table}

Meanwhile, an always-false baseline achieved 73.0\% accuracy on seen partitions and 82.6\% on novel partitions. On novel rewrites, Direct---which had seen all 54 test wordings during training---predicted false 86.5\% of the time and reached 83.8\% accuracy, yielding lower decision loss than always answering false (0.140 versus 0.174 at refusal cost 0.3). Yet Direct incurred higher NLL and higher decision cost than the fit-query prior across all four evaluation groups (Table~\ref{tab:qa}; fit-query prior scored 0.132 versus 0.133 for Symbolic on novel events, Fig.~\ref{fig:6}c).

\subsection{Program averaging and decision cost}
Under selective prediction (cost 0 correct, 1 error, 0.3 refusal; answering when $\max_a b_a \ge 0.70$), we stratified trials post hoc by whether Peak's interpreted table was exact or incorrect (Fig.~\ref{fig:7}). On rephrased novel events, Mixture accepted only 22.4\% of trials with incorrect parses (down from 31.8\% for Peak), which lifted overall accepted accuracy from 87.9\% to 91.7\%. At the same time, however, Mixture refused 37.6\% of trials whose Peak interpretation was already exact (up from 11.6\% for Peak), cutting overall coverage from 57.0\% to 40.6\% (Fig.~\ref{fig:7}c).

\panel{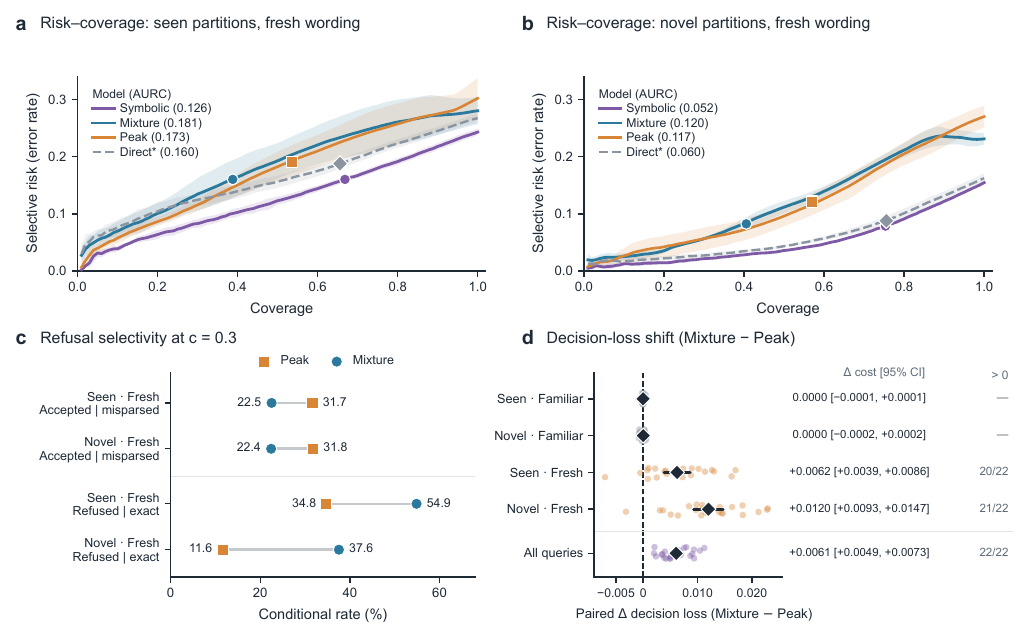}{Selective answering under rephrasing.}{Panels show the original non-renormalizing Mixture. (a,b) Risk among accepted answers as coverage varies. Lower area under the risk--coverage curve (AURC) is better. Direct (*) saw the sentences during fitting. (c) We stratified both executors by Peak's table accuracy. (d) Animal-paired differences in cost with 95\% intervals. Positive values favor Peak.}

Under the evaluated non-renormalizing Mixture implementation, refusal costs outweighed the avoided errors, and mean animal-paired decision cost increased relative to Peak by $+0.0120$ on rewrites of novel partitions ($[0.0093,0.0147]$) and by $+0.0062$ on rewrites of seen partitions ($[0.0039,0.0086]$, Fig.~\ref{fig:7}d). Across the full risk--coverage curve on novel rewrites (Fig.~\ref{fig:7}a,b), AURC was similar for the original Mixture (0.120) and Peak (0.117), while the renormalized variant reached 0.096, compared with 0.052 for Symbolic, 0.055 for the fit-query prior, and 0.060 for Direct.

Across the 54 questions and three parser seeds, retained top-16 mass had mean 0.954 and median 0.998 (one value per question and parser seed). The renormalized results come from a replay using frozen parser checkpoints and saved neural posteriors. Candidate weights are fixed by parser and question, so this comparison required no model training.

\section{Discussion and limitations}
A question targeting a rare behavioral event can earn deceptively strong trial accuracy for two opposite reasons: a model may genuinely detect the rare trials where the event occurs, or it may default to answering false on nearly every trial. On our novel partitions, always predicting false was already correct on 82.6\% of trials. Even a semantic parser that identifies the predicate family can miss a single threshold comparator boundary (such as $\ge 0.125$ versus $>0.125$) and can still agree on most trials outside that boundary cell. Inspecting complete answer tables across all 20 behavioral states exposes the exact states that separate competing interpretations before trial prevalence masks them.

Our neural decoding comparisons also clarify why the choice of training target and readout parameterization matters. Structured assigned higher probability mass to observed stimulus--choice disagreements on conflict trials than Independent and achieved lower stimulus--choice joint log loss, yet its two marginal argmax predictions identified fewer conflicts (13.3\% versus 23.2\% CBC). When most probability mass concentrates along congruent stimulus--choice diagonals, optimizing a shared distribution can simultaneously improve full-state log loss while pulling both marginal modes toward agreement. Session-specific logistic regression matched Structured in state NLL even though D128 was jointly trained from scratch across 29 sessions for 300 steps, whereas logistic regression was fit separately within each session. Conditional AUROC also favored session logistic over D128 Structured for stimulus (0.686 versus 0.659) and choice (0.696 versus 0.665). This comparison therefore limits the conclusion to this lightweight joint-fit setting. It does not establish how a larger pretrained backbone would perform, since the external pretrained encoders overlapped with development sessions and were excluded from the primary evaluation.

At the decision stage, the original non-renormalizing program mixture lowered query log loss while raising selective decision cost, whereas renormalizing the retained top-16 mass lowered both log loss and decision cost. Distributing probability across alternative candidate interpretations guarded against catastrophic single-parse mistakes, cutting log loss by more than half on rephrased novel questions. Under the original implementation, Mixture had lower coverage and higher decision cost at a refusal price of 0.3, even as accepted accuracy rose. The paired replay found a lower decision cost after renormalization, consistent with leaving retained top-16 probability mass unnormalized contributing to the original cost increase. On the fixed novel-fresh set, the replay lowered NLL, decision cost, and AURC while increasing coverage relative to the original Mixture. In interactive neuroscientific workflows, separating these sources of uncertainty suggests distinct policies: ambiguity over wording is naturally resolved by prompting for clarification, whereas weak neural evidence warrants abstention.

\subsection{Limitations}
Our question inventory contained 54 fixed Boolean conjunctions evaluated with the same frozen ClauseCompiler across neural predictions. This allows the parser to default to a Boolean answer type; mixed-type questions and independently authored questions remain important next evaluations. Seen and novel partitions also differed in predicate family and event prevalence, limiting how cleanly wording effects can be separated from base-rate differences. The language encoder comparison used three seeds and showed substantial seed variation, so small differences between backbones should be interpreted cautiously.

The neural input window spanned $-200$\,ms to $+800$\,ms around stimulus onset and includes motor execution and reward feedback. Our findings therefore concern retrospective trial decoding rather than purely pre-movement sensory readout. Few-shot adaptation to ten additional animals showed no reliable improvement over session-specific linear baselines, and external pretrained encoders overlapped with development sessions. Finally, all evaluation labels and alignments reflect a post hoc audit after initial test inspection (Section~\ref{sec:audit}); prospective evaluation with held-out animals and independently authored questions is needed.

\section{Conclusion}
Factoring neural question answering into a shared 20-state posterior and an auditable finite-table program compiler makes it possible to measure which event a question describes, how strongly the neural recording supports that event, and whether the resulting answer justifies acting rather than abstaining. Across the 29 post hoc corrected evaluation sessions (22 mice), Structured improved full 20-state NLL over independent task heads ($-0.120$ nats after the zero-contrast correction) and empirical state frequencies ($-0.090$ nats). This advantage transferred to downstream queries about previously seen events. On rephrased novel events, semantic interpretation governed both query log loss and the direction of the neural contribution relative to empirical priors. The original program mixture reduced query NLL from 1.465 to 0.586 but increased decision cost to 0.213 versus 0.200 for Peak. In a replay, renormalizing retained top-16 mass reduced NLL to 0.471 and cost to 0.189. Decision cost was lower than Peak by 0.0109 (95\% paired animal-bootstrap interval $[-0.0131,-0.0086]$, 22/22 animals).

\bibliographystyle{unsrtnat}
\bibliography{spikejev}
\clearpage
\section*{Appendix}
\setcounter{figure}{0}\renewcommand{\thefigure}{S\arabic{figure}}
\renewcommand{\theHfigure}{supp.\arabic{figure}}
\subsection*{Behavior and decoded probabilities}
At each signed contrast, we compared the observed fraction of rightward choices with the mean probability assigned to that choice. We then separated trials by the actual choice. The lower panels compare rightward choices following stimuli on opposite sides. Their sample sizes reflect how often the animal chose the stimulus side.

\panel{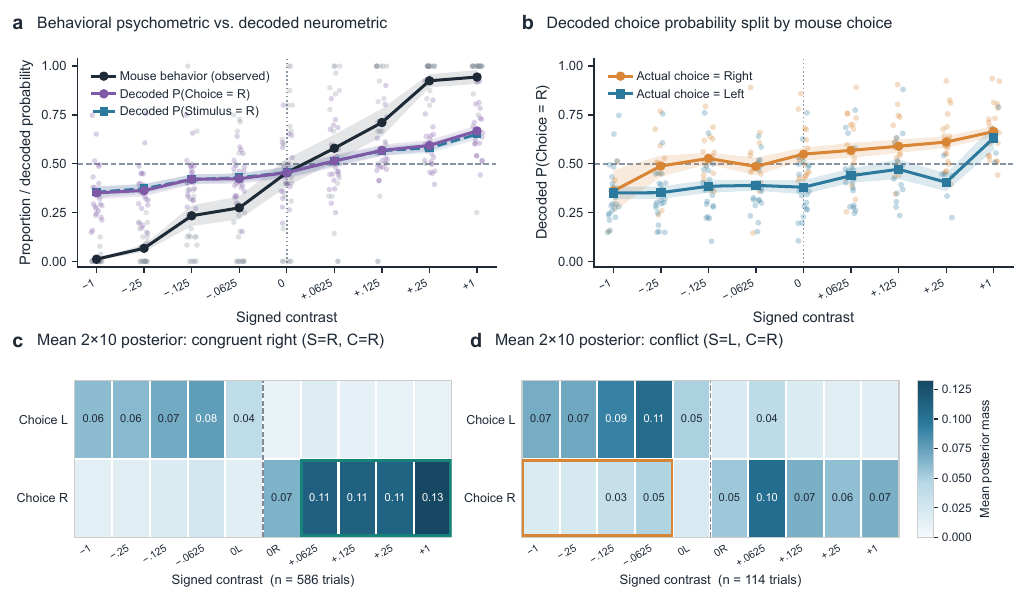}{Behavior and decoded probabilities.}{(a) Observed choices and posterior estimates across contrasts. (b) Choice probabilities conditional on observed choice. (c,d) Mean state distributions for 586 congruent right choices and 114 right choices following a left stimulus. Cells with probability below 0.03 are left unlabeled. Zero contrast retains two assigned sides in the state table.}

\subsection*{Alternative neural representations}
On the development sessions, we compared D128 with four pretrained encoders: MTM \citep{mtm}, NDT-Stitch \citep{ndt}, POYO+ \citep{poyo_plus}, and POSSM \citep{possm}. POYO+ achieved the lowest full-state NLL (1.937 versus 2.319 for D128). The difference was smaller for rephrased novel events, where Mixture incurred decision losses of 0.203 and 0.208, respectively. We repeated downstream fitting with one checkpoint per external encoder. The pretraining inventory overlapped the development sessions.

\panel{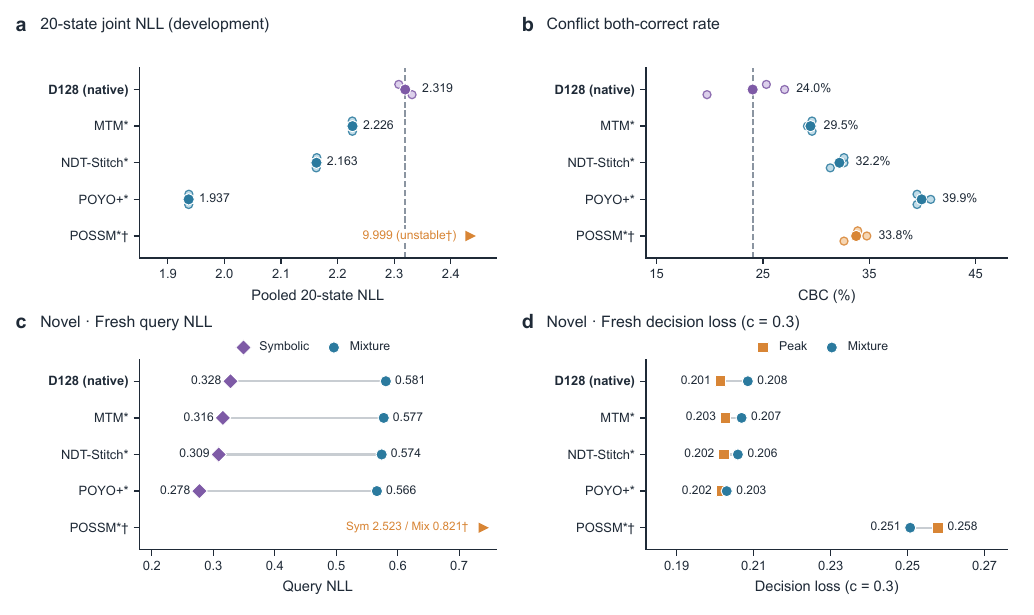}{Encoder comparisons on development data.}{State NLL and conflict recovery are shown alongside downstream performance for novel rewrites. Asterisks mark external checkpoints with possible exposure to the recordings. POSSM yielded numerically unstable losses.}

\subsection*{Adapting to a new recording}
For each of ten additional mice, we froze the shared parameters and fitted a new projection, session coordinates and two offsets using the first 32 or 64 answered trials. We used 200 full-batch Adam updates with cosine decay and initial learning rates 0.003 for the projection and 0.03 otherwise. We fitted a logistic model per task on the same trials. Both training budgets used the same evaluation period, starting at least 20 seconds after the 64th input window. It included 1,728 trials, 1,543 with a defined stimulus side.

\panel{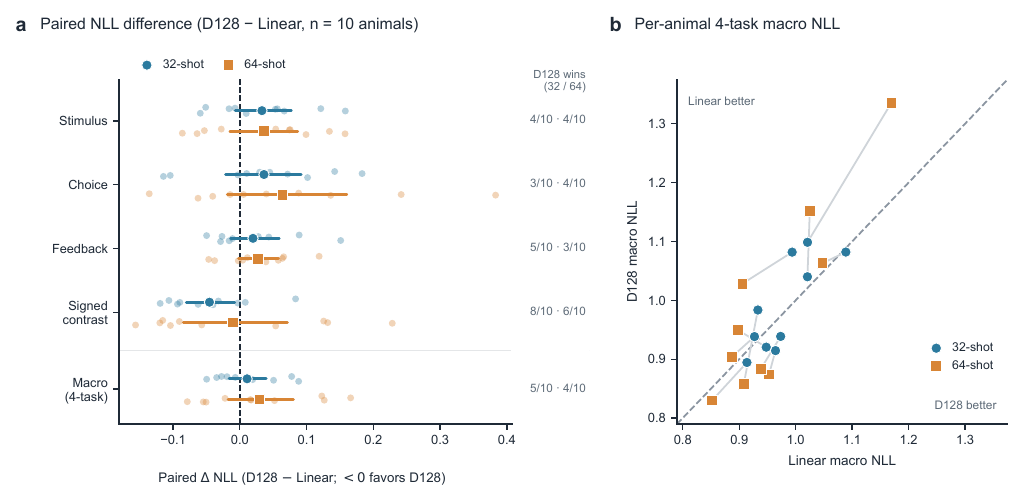}{Exploratory few-shot adaptation.}{Paired loss differences by task and per-animal means across four tasks. Negative differences favor D128. Animals are paired across budgets.}

At 32 trials, the mean four-task NLL difference against the linear fit was $+0.0109$ (95\% paired interval $[-0.0159,0.0394]$). At 64 trials, it was $+0.0294$ ($[-0.0177,0.0802]$). D128 had lower loss in five of ten animals at 32 trials and four of ten at 64 trials.

\end{document}